%% file: main.tex
\documentclass[10pt,twocolumn,letterpaper]{article}

\usepackage[pagenumbers]{cvpr}

\input{preamble}

\definecolor{cvprblue}{rgb}{0.21,0.49,0.74}
\usepackage[pagebackref,breaklinks,colorlinks,allcolors=cvprblue]{hyperref}

\def\confName{CVPR}
\def\confYear{2027}

\title{Ego-LAM: Learning Action-Grounded Latent Actions from Egocentric Human Videos for Robot Manipulation}

\author{
Xiang Liu\textsuperscript{*} \quad
Jun Lei\textsuperscript{*} \quad
Liulong Ma\textsuperscript{\textdagger} \quad
Shuyan Zhang\\[3pt]
Automotive New Technology Research Institute, BYD Company Limited\\[3pt]
{\tt\small liu.xiang40@byd.com \quad lei.jun8@byd.com \quad LiulongMa@outlook.com \quad zhang.shuyan@byd.com}\\[3pt]
{\small \textsuperscript{*}Equal contribution. \quad \textsuperscript{\textdagger}Corresponding author.}
}

\begin{document}
\maketitle

\input{fig/teaser}
\input{sec/0_abstract}
\input{sec/1_intro}

\input{sec/2_related}
\input{sec/3_method}

\input{sec/4_experiments}

\input{sec/5_conclusion}
\input{sec/A_appendix}

{\small
\bibliographystyle{ieeenat_fullname}
\bibliography{refs}
}

\end{document}

%% file: preamble.tex
\usepackage{amsmath}
\usepackage{amssymb}
\usepackage{amsfonts}
\usepackage{mathtools}
\usepackage{booktabs}
\usepackage{multirow}
\usepackage{graphicx}
\usepackage{xcolor}
\usepackage{xspace}
\usepackage{caption}
\usepackage{tikz}
\usetikzlibrary{arrows.meta,positioning,calc,fit,backgrounds,shapes.geometric,patterns}
\usepackage{pifont}

\usepackage{cuted}
\usepackage{currfile}

\newcommand{\hala}{Ego-LAM\xspace}

\newcommand{\pizerofive}{\texorpdfstring{$\pi_{0.5}$}{pi0.5}\xspace}

\newcommand{\Cact}{C_{\mathrm{act}}}          
\newcommand{\za}{z_a}                          
\newcommand{\Eact}{E_{\mathrm{act}}}           
\newcommand{\Dact}{D_{\mathrm{act}}}           
\newcommand{\Evis}{E_{\mathrm{vis}}}           
\newcommand{\achunk}{a_{t:t+H}}                
\newcommand{\softplus}{\operatorname{softplus}}

\definecolor{figink}{RGB}{62,62,62}      
\definecolor{figline}{RGB}{115,115,115}  
\definecolor{pblue}{RGB}{222,235,247}
\definecolor{sblue}{RGB}{108,151,196}
\definecolor{porange}{RGB}{253,234,214}
\definecolor{sorange}{RGB}{211,151,92}
\definecolor{pgreen}{RGB}{226,240,227}
\definecolor{sgreen}{RGB}{116,169,122}
\definecolor{ppurple}{RGB}{233,228,244}
\definecolor{spurple}{RGB}{148,130,186}
\definecolor{pgray}{RGB}{244,244,244}
\definecolor{sgray}{RGB}{158,158,158}
\definecolor{figred}{RGB}{197,112,112}
\definecolor{pred}{RGB}{249,231,231}

\tikzset{
  fbox/.style={draw=sgray, fill=pgray, rounded corners=2.5pt, line width=0.55pt,
               align=center, inner sep=5pt, text=figink},
  fchip/.style={fbox, inner sep=3.5pt, rounded corners=1.5pt, font=\sffamily\scriptsize},
  farr/.style={-{Stealth[length=2.4mm, width=1.7mm]}, line width=0.6pt, draw=figline},
  fdarr/.style={farr, dashed},
  flbl/.style={font=\sffamily\scriptsize, text=figink, align=center},
  ftag/.style={font=\sffamily\tiny, text=figink!80, align=center, inner sep=2pt},
  fhead/.style={font=\sffamily\small\bfseries, text=figink, align=center},
  fpanel/.style={rounded corners=4pt, line width=0.5pt},
  pics/film/.style={code={
    \draw[line width=0.4pt, draw=figink!70, fill=white, rounded corners=0.4pt]
      (-0.17,-0.12) rectangle (0.17,0.12);
    \foreach \x in {-0.135,-0.05,0.035,0.12}{
      \fill[figink!45] (\x,-0.105) rectangle ++(0.035,0.03);
      \fill[figink!45] (\x,0.075) rectangle ++(0.035,0.03);
    }
  }},
  pics/snow/.style={code={
    \foreach \a in {90,30,150}{
      \draw[line width=0.4pt, figink!65] (\a:0.085) -- (\a+180:0.085);
    }
    \fill[figink!65] (0,0) circle (0.012);
  }},
  pics/arm/.style={code={
    \draw[line width=0.55pt, figink!70, line cap=round]
      (-0.14,-0.13) -- (-0.02,0.03) -- (0.09,0.07);
    \draw[line width=0.55pt, figink!70, line cap=round] (-0.19,-0.13) -- (-0.09,-0.13);
    \fill[figink!70] (-0.02,0.03) circle (0.018);
    \fill[figink!70] (-0.14,-0.13) circle (0.018);
    \draw[line width=0.5pt, figink!70, line cap=round] (0.09,0.07) -- (0.15,0.11);
    \draw[line width=0.5pt, figink!70, line cap=round] (0.09,0.07) -- (0.155,0.035);
  }},
  pics/vq/.style={code={
    \foreach \i in {0,1,2} \foreach \j in {0,1}{
      \draw[line width=0.35pt, figink!60, fill=white]
        (\i*0.075, \j*0.075) rectangle ++(0.06,0.06);
    }
    \fill[figink!55] (0.075,0) rectangle ++(0.06,0.06);
  }},
}

%% file: fig/teaser.tex
\begin{strip}
\centering
\includegraphics[width=\textwidth]{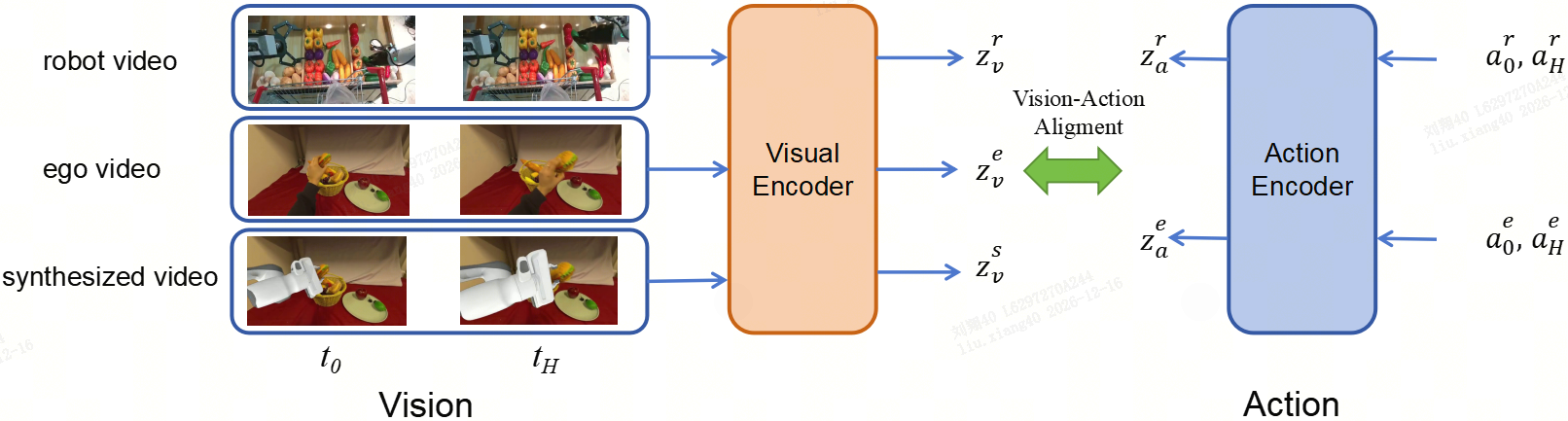}
\captionof{figure}{\textbf{\hala overview.} \hala extracts latent action features from robot, egocentric human, and synthetic videos with a visual encoder and an action encoder (VQ-VAE). An MSE objective then aligns the latent actions of the two encoders in a shared space, grounding visual features in \emph{executable} actions rather than an EMA-teacher proxy as in CLAP and yielding stronger, more transferable action representations.}
\label{fig:teaser}
\vspace{0.5em}
\end{strip}

%% file: sec/0_abstract.tex
\begin{abstract}
Vision-language-action (VLA) models are limited by the scarcity of robot action labels, while egocentric human videos offer manipulation experience at a scale that teleoperation cannot match.
Latent action models (LAMs) bridge this gap, but for human videos---which carry no action labels---existing contrastive recipes align visual latents with an exponential moving average (EMA) teacher copy of the visual encoder, so human-derived latent actions are never directly grounded in an executable action vocabulary.
We present \hala (Ego-to-Robot Alignment of Latent Actions), a latent action model that makes this grounding explicit by aligning human-video latents onto an executable robot action vocabulary.
We train an action vector-quantized variational autoencoder (VQ-VAE) on robot and synthetic data to learn an executable action vocabulary. We then train a visual VQ-VAE and use a mean-squared-error (MSE) objective to \emph{directly} align its visual latent actions to the action codes, thereby grounding them in executable actions.
On the unified benchmark, \hala achieves the best visual-to-action reconstruction among all compared variants, indicating that it recovers latent actions from ego and robot videos more accurately.
Direct action-grounded alignment improves visual-to-action reconstruction by about $12\times$ on human and $27\times$ on robot data over the original CLAP recipe, yielding substantially stronger latent actions for VLA pretraining.
This report validates \hala as a latent action model only; evaluation of downstream VLA policies trained on the grounded latents is deferred to follow-up work. We describe the proposed three-tower policy architecture and our large-scale data pretraining plan in \cref{sec:appendix}.
\end{abstract}

%% file: sec/1_intro.tex
\section{Introduction}
\label{sec:intro}

Vision-language-action (VLA) models have emerged as a general recipe for robot manipulation: a pretrained vision-language backbone is coupled to an action decoder and fine-tuned on robot demonstrations~\cite{brohan2023rt1,brohan2023rt2,kim2024openvla,octo2024,black2024pi0,black2025pi05,nvidia2025gr00t}.
Yet the data required by this recipe---teleoperated robot trajectories with dense action labels---are expensive to collect, and even the largest cross-embodiment corpora~\cite{oxe2023,droid2024,agibot2025} remain orders of magnitude smaller than the video record of human manipulation.
Egocentric human datasets~\cite{ego4d2022,egoexo4d2024,egodex2025,egoverse2025} capture everyday bimanual skill at web scale, but they contain no robot actions, and the human hand differs from any robot end-effector in morphology, dynamics, and viewpoint statistics.

Latent action models (LAMs) learn action-like latents from unlabeled video.
LAPA~\cite{ye2025lapa} learns discrete latent actions from frame-pair visual transitions without robot action labels, but its reconstruction-only objective leaves the latents entangled with scene appearance and camera motion.
Villa-X~\cite{chen2025villax} adds a proprioceptive forward-dynamics branch to ground latent actions in robot physical states, yet this proprioceptive signal is absent in pure egocentric human videos.
ConLA~\cite{dai2026conla} instead disentangles motion from visual content through a contrastive objective with action-category and temporal priors, but the resulting latents are still not grounded in an executable action vocabulary.

CLAP~\cite{zhang2026clap} first learns an executable action vocabulary with a vector-quantized variational autoencoder (VQ-VAE) over robot trajectories (Act-VAE), then trains a visual VQ-VAE (VD-VAE) with a SigLIP-style loss~\cite{siglip2023} to align visual and action representations.
However, its alignment targets are \emph{source-specific}: robot samples align to Act-VAE encodings, whereas human videos---which lack action labels---align to an exponential moving average (EMA) teacher copy of the visual inverse encoder, a visual self-consistency surrogate.
As we show in \cref{sec:exp-tokenizer}, this asymmetry is directly measurable in reconstruction: decoding the CLAP visual latents through the Act-VAE yields trajectory errors much larger than those of an action-grounded model on human data, and the gap persists on robot data.
The alignment that matters for transfer---human video $\leftrightarrow$ executable action codes---is precisely the one that is never directly optimized on human data.

This report makes that alignment the training target, from data synthesis to the alignment objective.
We present \hala (Ego-to-Robot Alignment of Latent Actions), an action-grounded latent action model that aligns ego-robot action representations.
We propose a direct mean-squared-error (MSE) alignment that regresses visual features of robot, human, and synthetic videos onto the quantized Act-VAE codes, grounding latent actions in executable actions. Unlike the SigLIP loss, which ignores the norm of the features and saturates easily, MSE provides a much more stable and tight alignment. To extend this grounding to human videos, which carry no action labels, we use the ego2robot tool of LoongForge~\cite{LoongForge2026} (implementing the Qwen-RobotManip pipeline~\cite{qwenrobotmanip}) to retarget egocentric human episodes onto multiple robot embodiments (e.g., Franka, ALOHA, ARX), whose retargeted actions serve as action anchors for the human videos. We systematically ablate the design space---alignment loss, frozen vs.\ jointly trained action branch, fixed vs.\ learned logit scale, and codebook capacity---on a unified benchmark covering human and robot evaluation data (\cref{sec:exp-tokenizer}).

On the unified benchmark, our \hala model achieves the best visual-to-action reconstruction on both human and robot data (visual-decoding MSE $0.027$ and $0.0011$ on the human and robot evaluation sets, respectively).
This is an order-of-magnitude improvement over the original CLAP alignment, showing that grounding human-video latents in an executable action vocabulary---rather than in a visual self-consistency surrogate---yields substantially better latent actions.

%% file: sec/2_related.tex
\section{Related Work}
\label{sec:related}

\paragraph{Vision-language-action foundation models.}
VLAs adapt pretrained vision-language models to robot control, from the discretized actions of RT-1/RT-2~\cite{brohan2023rt1,brohan2023rt2} to open generalist policies such as OpenVLA and Octo~\cite{kim2024openvla,octo2024}, diffusion- and flow-based heads~\cite{diffusionpolicy2023,black2024pi0,rdt2025}, and large-scale cross-embodiment training~\cite{oxe2023,droid2024,agibot2025,gr22024,nvidia2025gr00t}.
\pizerofive~\cite{black2025pi05} couples a PaliGemma backbone with a flow-matching action expert and co-trains on heterogeneous sources (multi-environment robot data, cross-embodiment data, subtask annotations, and web data) to generalize to unseen homes.
Our work targets the latent action model that supplies such policies with grounded action representations learned from human video.

\paragraph{Latent action models and human-video pretraining.}
LAMs learn action-like latents from unlabeled video via inverse/forward dynamics with an information bottleneck~\cite{genie2024,ye2025lapa,univla2025}.
LAPA~\cite{ye2025lapa} pretrains a VLA on VQ latent actions and adapts to robot actions; UniVLA~\cite{univla2025} makes latents task-centric.
A growing literature diagnoses what these latents contain: Zhang et al.~\cite{zhang2025lamlearn} show analytically that reconstruction-trained LAMs can absorb exogenous noise rather than controllable change; Bu et al.~\cite{bu2026whatmatters} systematically benchmark 41 LAM design choices; GDLAM~\cite{gdlam2026} disentangles latents into causally distinct groups; CD-LAM~\cite{cdlam2026} debiases latents against visual confounders for world-model controllability.
CLAP~\cite{zhang2026clap} is the most closely related work: it learns an executable action vocabulary (Act-VAE) and a visual tokenizer (VD-VAE) with a SigLIP-style contrastive loss.
Its positive is \emph{source-specific}: robot samples align to stop-gradient Act-VAE encodings, but human videos---lacking action labels---align instead to the visual latent of an EMA teacher.
Our variant removes this asymmetry: by synthesizing action-anchored robot replays of human episodes, \emph{every} video, human included, is aligned directly to the quantized action codes with a direct MSE objective rather than a sigmoid-contrastive surrogate.
Our tokenizer ablations complement the study of~\cite{bu2026whatmatters} by covering an alignment-target axis that it does not examine.

\paragraph{Robot data synthesis from human video.}
Egocentric corpora---Ego4D~\cite{ego4d2022}, Ego-Exo4D~\cite{egoexo4d2024}, EgoDex~\cite{egodex2025}, EgoVerse~\cite{egoverse2025}---provide manipulation video at a scale that robot teleoperation cannot reach~\cite{ye2026datapyramid}.
One line of work converts human video into robot training data through retargeting and visual replacement, a paradigm introduced by Qwen-RobotManip~\cite{qwenrobotmanip} and scaled by Ego2Robot~\cite{wang2026ego2robot}.
The pipeline combines arm segmentation (SAM3~\cite{sam3}), hand inpainting (ProPainter~\cite{propainter2023}), robot base-placement search, morphology-aware IK in MuJoCo~\cite{mujoco2012,mink}, and depth-aware compositing~\cite{depthanything3}, amplifying $\sim$1{,}900 hours of egocentric video into over 18{,}000 hours of synthetic robot data across 15 morphologies.
Human2Robot~\cite{xie2026human2robot} instead learns from \emph{real} synchronized human--robot pairs collected by VR teleoperation, and EgoScale~\cite{zheng2026egoscale} pretrains directly on action-labeled human video with retargeted hand joints.
We use the ego2robot tool of LoongForge~\cite{LoongForge2026}, which implements this paradigm, but for a different purpose: rather than policy training data alone, we produce \emph{frame-aligned multi-embodiment views of the same action} as alignment supervision for the tokenizer.

\paragraph{Contrastive representation learning.}
SigLIP~\cite{siglip2023} replaces softmax contrastive learning with a pairwise sigmoid loss, removing the need for a global normalization and scaling to large negative pools; DINOv3~\cite{dinov3} provides self-supervised visual features whose patch tokens form a strong basis for representing motion.
We depart from the sigmoid-contrastive formulation for video$\leftrightarrow$action alignment: a direct MSE objective matches both the direction and the magnitude of the target codes and optimizes the same Euclidean metric used by nearest-neighbor decoding.
DINOv3 features remain the frozen representation for the tokenizer.

%% file: sec/3_method.tex
\section{Method}
\label{sec:method}

\subsection{Preliminaries}
\label{sec:prelim}

\paragraph{CLAP.}
CLAP~\cite{zhang2026clap} builds a latent action tokenizer from human videos in two stages.
\emph{Stage 1 (Act-VAE)} trains a VQ-VAE~\cite{vqvae2017} on robot action chunks of dimension $d_a$, producing an executable action vocabulary. Specifically, an encoder $\Eact$ maps $\achunk$ to $n_c$ codes quantized against a codebook $\Cact$ of capacity $V$, and a decoder $\Dact$ reconstructs the chunk.
\emph{Stage 2 (VD-VAE)} trains a visual inverse-dynamics model $\Evis$ on frame pairs $(o_t, o_{t+H})$ and uses a SigLIP-style loss to align its visual action codes with the executable action space learned in Stage 1.
However, its alignment targets are \emph{source-specific}: robot chunks align to stop-gradient Act-VAE encodings, whereas human transitions---lacking action labels---align to an \emph{EMA teacher} copy of the visual inverse encoder run on clean features.

\paragraph{Ego2Robot.}
The alignment objective of \cref{sec:lam} requires visual transitions of \emph{the same underlying action} observed under different embodiments.
Because large-scale paired human--robot data are unavailable, we synthesize such data with the human-to-robot synthesis tool of LoongForge~\cite{LoongForge2026}, following Ego2Robot~\cite{wang2026ego2robot}.
The tool implements the pipeline introduced by Qwen-RobotManip~\cite{qwenrobotmanip}---hand/forearm segmentation, video inpainting of the human hands, per-morphology base-placement search and inverse kinematics, and depth-aware compositing of MuJoCo renders into the cleaned background; we refer the reader to those works for pipeline details.

\paragraph{Datasets.}
\label{sec:datasets}
\Cref{tab:data} summarizes the data used in this work.
We train on 238{,}610 egocentric human episodes (EgoDex/EgoVerse~\cite{egodex2025,egoverse2025}), 97{,}637 real-robot episodes (including AgiBot~\cite{agibot2025}), and 44{,}406 multi-embodiment synthetic episodes retargeted from human videos by ego2robot, totaling 196.78M frames ($\approx$2{,}632 hours; \cref{tab:data}).
Action labels for all human and synthetic episodes are computed with the retargeting scheme of ego2robot, so every human episode carries an action anchor.

\begin{table}[t]
\centering
\small
\setlength{\tabcolsep}{6pt}
\resizebox{\columnwidth}{!}{%
\begin{tabular}{lrrr}
\toprule
Source & Episodes & Frames & Hours \\
\midrule
Human~\cite{egodex2025,egoverse2025} & 238{,}610 & 43.98M & 610.8 \\
Robot~\cite{agibot2025} & 97{,}637 & 128.10M & 1{,}779.2 \\
Synthetic & 44{,}406 & 24.69M & 241.9 \\
\midrule
Total & 380{,}653 & 196.78M & 2{,}631.9 \\
\bottomrule
\end{tabular}}
\caption{\textbf{Training data.} We use egocentric human video, real-robot episodes, and multi-embodiment synthetic replays retargeted from human videos by ego2robot (frame-aligned with the source) for cross-embodiment alignment. Hours are computed at each source's frame rate.}
\label{tab:data}
\end{table}

\subsection{Ego-to-Robot Alignment of Latent Actions}
\label{sec:lam}

\input{fig/tokenizer}

\paragraph{Architecture.}
\hala (\cref{fig:tokenizer}) comprises an action VQ-VAE and a visual VQ-VAE.
The action VQ-VAE consists of a transformer encoder $\Eact$, a transformer decoder $\Dact$, and a VQ codebook $\Cact$ of capacity $V$. During Stage-1 training, $\Eact$ encodes the action $a_0 \to a_H$ into $n_c$ discrete action codes $z_q \in \mathbb{R}^{n_c \times d}$ quantized against $\Cact$, and $\Dact$ reconstructs the action, producing an executable action codebook.
The visual VQ-VAE operates on frozen DINOv3 features of a frame pair $(o_t, o_{t+H})$: an inverse-dynamics transformer encoder emits the visual code, and a forward-dynamics decoder takes the current DINO feature $f_0$ and the visual code to predict the future DINO feature $f_H$. In Stage 2, the visual codes are aligned to the action codes of the same demonstration, grounding the visual latents in the same action codebook $\Cact$.

\paragraph{Action-grounded alignment.}
Let $v_i$ denote a visual code and $u_j$ an action code.
We form two pools: the \emph{video pool} contains a batch of features from robot, human, and synthetic data, and the \emph{action pool} contains the corresponding action codes.
Each video has exactly one positive---the action code of the same demonstration; human and its corresponding synthetic data share the same action codes.
Crucially, the positive target is the \emph{action-VAE code}, not an EMA visual feature, so human visual latents are aligned onto the executable vocabulary.
The heterogeneous-embodiment synthetic views of a human episode act as embodiment bridges: paired with the human video and sharing its action code, they teach the visual encoder to map the same action performed by a human hand and by a robot arm onto the same executable code, easing the transfer from egocentric video to robot actions.
We consider two instantiations of this alignment.

\paragraph{SigLIP alignment (contrastive baseline).}
With $\ell_2$-normalized features, the label matrix $Y \in \{-1,1\}^{N_v \times N_a}$ assigns $+1$ to the positive action column of each video row and $-1$ to all others.
With logits
\begin{equation}
\ell_{ij} = e^{s}\, \langle v_i, u_j \rangle + b ,
\label{eq:logits}
\end{equation}
the merged SigLIP loss is the row-normalized sigmoid loss in both directions:
\begin{align}
\mathcal{L}_{v \to a} &= \frac{1}{N_v} \sum_{i,j} \softplus\!\big( -Y_{ij}\,\ell_{ij} \big), \label{eq:sigv2a}\\
\mathcal{L}_{\mathrm{SigLIP}} &= \tfrac{1}{2}\big( \mathcal{L}_{v \to a} + \mathcal{L}_{a \to v} \big),
\label{eq:siglip}
\end{align}
where $N_v$ is the number of video rows and $\mathcal{L}_{a \to v}$ is the analogous term in the action-to-video direction.
The log-scale $s$ is learned or fixed (\cref{tab:params}); the pools are all-gathered across GPUs so that negatives span the global batch while positives stay rank-local.

\paragraph{MSE alignment.}
The sigmoid loss aligns only the \emph{direction} of normalized features and leaves their magnitude free; moreover, its gradient saturates once positives are moderately similar, so it never pulls the visual latent tightly onto the code. Decoding, however, quantizes by Euclidean nearest neighbor.
We therefore regress each pre-quantization visual code token directly onto its positive codebook entry:
\begin{equation}
\mathcal{L}_{\mathrm{align}} = \frac{1}{N} \sum_i \big\| v_i - \mathrm{sg}\!\left( \Cact[\mathcal{I}_i] \right) \big\|^2 ,
\label{eq:mse}
\end{equation}
where $N$ is the number of visual tokens, $\mathcal{I}_i$ is the action-branch code index corresponding to visual token $i$, $\Cact[\mathcal{I}_i]$ the corresponding stop-gradient action code, and the squared distance is averaged per dimension.
This objective continuously pulls the visual code toward the corresponding action code, yielding better alignment between visual and action representations.

\paragraph{Training objective.}
In Stage 1, the Act-VAE is trained with an action reconstruction loss and VQ regularization:
\begin{equation}
\mathcal{L}_{\mathrm{s1}} = \alpha_{\mathrm{rec}}\,\mathcal{L}_{\mathrm{recon}}^{\mathrm{act}} + \mathcal{L}_{q} + \beta\,\mathcal{L}_{\mathrm{commit}},
\label{eq:s1loss}
\end{equation}
where $\mathcal{L}_{\mathrm{recon}}^{\mathrm{act}}$ is the MSE of the reconstructed action chunk, and $\mathcal{L}_{q}$ and $\mathcal{L}_{\mathrm{commit}}$ are the VQ codebook and commitment losses.
The full stage-2 loss combines future-feature reconstruction, VQ regularization, and alignment:
\begin{equation}
\mathcal{L}_{\mathrm{s2}} = \alpha_{\mathrm{rec}}\,\mathcal{L}_{\mathrm{recon}} + \mathcal{L}_{q} + \beta\,\mathcal{L}_{\mathrm{commit}} + \alpha_{\mathrm{align}}\,\mathcal{L}_{\mathrm{align}}.
\label{eq:s2loss}
\end{equation}
Our MSE configuration uses $\mathcal{L}_{\mathrm{align}}$ from \cref{eq:mse} with the weights $(\alpha_{\mathrm{rec}}, \beta, \alpha_{\mathrm{align}})$ of \cref{tab:params}. The SigLIP variants use $\mathcal{L}_{\mathrm{align}}{=}\mathcal{L}_{\mathrm{SigLIP}}$.

%% file: fig/tokenizer.tex
\begin{figure*}[t]
\centering
\includegraphics[width=\textwidth]{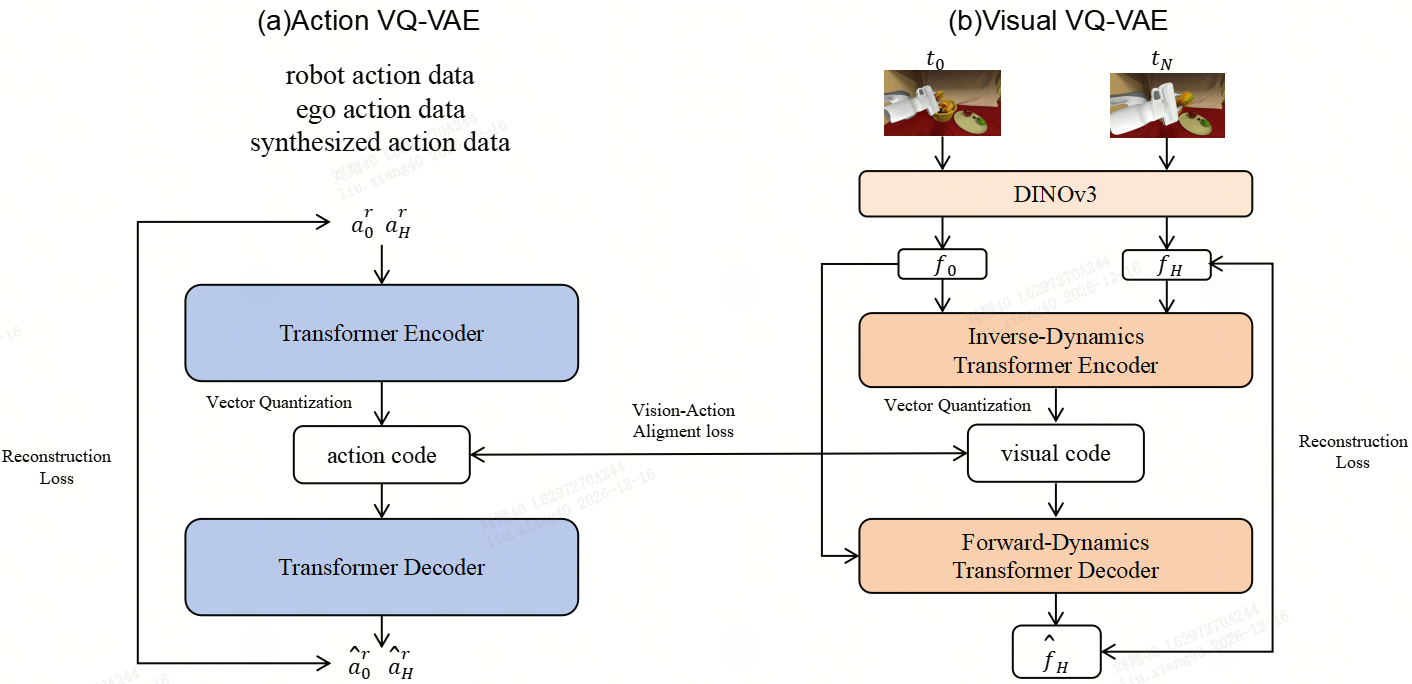}
\caption{\textbf{Ego-to-Robot Latent Action Model.} (a) The action VQ-VAE encodes ground-truth or synthesis-anchored actions $a_0 \to a_H$ into executable action codes. (b) Frozen DINOv3 features of the frame pair $(o_t, o_{t+H})$ enter an inverse-dynamics transformer encoder that produces visual codes; the forward-dynamics decoder takes the DINO feature $f_0$ and the visual code as input and predicts the future DINO feature $f_H$. (c) The visual code is regressed by a direct MSE loss onto its corresponding action code, so that visual codes derived from egocentric human videos or robot videos are aligned directly onto the executable vocabulary rather than an EMA surrogate.}
\label{fig:tokenizer}
\end{figure*}

%% file: sec/4_experiments.tex
\section{Experiments}
\label{sec:exp}
\label{sec:exp-tokenizer}

\input{fig/tab_recon}
\input{fig/tab_agibot}

\paragraph{Setup.}
All LAM variants are evaluated on two complementary \textbf{held-out} sets, disjoint from the training episodes of \cref{tab:data}: a \textbf{human evaluation set} of 500 egocentric chunks and a \textbf{robot evaluation set} of 500 real-robot chunks.
The human chunks are \emph{static-head}: we retain only clips whose head camera translates by less than $0.02$\,m and rotates by less than $5^\circ$, so that visual change reflects manipulation rather than head motion.
Identical chunk metadata is used across runs.
We report the \textbf{MSE} of decoded absolute trajectories (\emph{vae}: action branch, the codebook upper bound; \emph{vis}: visual branch, the quantity that matters for human-video transfer) and \textbf{gain}, the relative MSE improvement over a hold-initial-pose baseline:
\begin{equation}
\mathrm{gain} = \frac{\mathrm{MSE}(a_{\mathrm{base}}, a) - \mathrm{MSE}(a, \hat{a})}{\mathrm{MSE}(a_{\mathrm{base}}, a)},
\label{eq:gain}
\end{equation}
where $a$ is the ground-truth trajectory, $\hat{a}$ the decoded prediction, and $a_{\mathrm{base}}$ the hold-initial-pose baseline. Higher gain is better; a negative value means worse reconstruction than simply holding the initial pose. The robot chunks move much less than the human chunks, so the two tables are not comparable.

\paragraph{Compared configurations.}
All variants share the same visual backbone and evaluation harness; they differ in the alignment loss, the action-branch training mode, the logit scale, and the codebook:
\begin{itemize}
\item \textbf{CLAP}: the original SigLIP-style recipe, whose human-side target is an EMA visual teacher; frozen action branch, learned logit scale.
\item \textbf{SigLIP}: action-grounded SigLIP alignment (\cref{eq:siglip}); joint action branch, learned scale.
\item \textbf{SigLIP + frozen}: SigLIP alignment with a frozen action branch and a fixed scale.
\item \textbf{SigLIP + fixed}: SigLIP alignment with joint training and a fixed scale.
\item \textbf{SigLIP + fixed + large}: SigLIP + fixed with the large codebook.
\item \textbf{Ours (MSE)}: direct MSE alignment (\cref{eq:mse}) with a frozen action branch.
\end{itemize}
Joint training continues to update $\Eact$, $\Dact$, and $\Cact$ under the stage-1 objective at a lower learning rate (\cref{tab:params}).
The frozen variants share one stage-1 (\dag), giving identical vae by construction; the large-codebook variant uses its own stage-1 (\ddag).

\paragraph{Action-grounded MSE alignment gives the best reconstruction.}
Our direct-MSE model attains the lowest visual-to-action error on both sets (vis MSE 0.0270 human / 0.0011 robot; gain $+0.648$ / $+0.919$; \cref{tab:recon,tab:agibot}), ahead of the best SigLIP variant (0.0692 / 0.0025) and far ahead of CLAP (0.3264 / 0.0294, about $12\times$ / $27\times$ worse).
CLAP's human-side positive is an EMA visual teacher, so its visual latents are never aligned to the executable vocabulary; the ranking \emph{Ours $>$ SigLIP $>$ CLAP} holds on both sets.

\paragraph{Design ablations.}
\Cref{tab:ablation} contrasts the design axes on the human set.
\emph{Alignment loss:} with the action branch frozen, direct MSE cuts the visual error of SigLIP by more than half (0.0270 vs.\ 0.0872).
The remaining blocks compare SigLIP variants along individual design axes.
\emph{Logit scale:} a fixed scale helps (0.0725 vs.\ 0.0863 learned).
\emph{Action branch:} freezing hurts SigLIP (vis MSE 0.0872 vs.\ 0.0725 joint) and joint training drifts the vocabulary (vae MSE $0.0185 \to 0.0326$); MSE aligns well while frozen (0.0270), avoiding this alignment--vocabulary trade-off.
\emph{Codebook:} a larger codebook barely changes visual error (0.0692 vs.\ 0.0725) but improves the action branch (vae MSE 0.0326 $\to$ 0.0098).

\input{fig/tab_ablation}

\paragraph{Implementation details.}
\Cref{tab:params} lists the symbols used in the text and their concrete values for the tokenizer.

\input{fig/tab_params}

%% file: fig/tab_recon.tex
\begin{table}[t]
\centering
\small
\setlength{\tabcolsep}{4pt}
\resizebox{\columnwidth}{!}{%
\begin{tabular}{l rr r}
\toprule
Model & vae MSE & vis MSE & vis gain \\
\midrule
CLAP$^{\dagger}$                  & 0.0185 & 0.3264 & $-3.250$ \\
SigLIP                            & 0.0324 & 0.0863 & $-0.124$ \\
SigLIP + frozen$^{\dagger}$       & 0.0185 & 0.0872 & $-0.135$ \\
SigLIP + fixed                    & 0.0326 & 0.0725 & +0.056 \\
SigLIP + fixed + large$^{\ddagger}$ & 0.0098 & 0.0692 & +0.099 \\
\textbf{Ours (MSE)}$^{\dagger}$ & 0.0185 & \textbf{0.0270} & \textbf{+0.648} \\
\bottomrule
\end{tabular}}
\caption{\textbf{Tokenizer evaluation on the human evaluation set.} Metric definitions are given in the Setup paragraph.}
\label{tab:recon}
\end{table}

%% file: fig/tab_agibot.tex
\begin{table}[t]
\centering
\small
\setlength{\tabcolsep}{4pt}
\resizebox{\columnwidth}{!}{%
\begin{tabular}{l rr r}
\toprule
Model & vae MSE & vis MSE & vis gain \\
\midrule
CLAP$^{\dagger}$                  & 0.0002 & 0.0294 & $-1.162$ \\
SigLIP                            & 0.0003 & 0.0246 & $-0.809$ \\
SigLIP + frozen$^{\dagger}$       & 0.0002 & 0.0307 & $-1.257$ \\
SigLIP + fixed                    & 0.0004 & 0.0025 & +0.816 \\
SigLIP + fixed + large$^{\ddagger}$ & 0.0002 & 0.0026 & +0.809 \\
\textbf{Ours (MSE)}$^{\dagger}$ & 0.0002 & \textbf{0.0011} & \textbf{+0.919} \\
\bottomrule
\end{tabular}}
\caption{\textbf{Tokenizer evaluation on the robot evaluation set}. Same harness and column definitions as \cref{tab:recon}. These chunks move much less than the human set, so values are \emph{not} comparable across tables.}
\label{tab:agibot}
\end{table}

%% file: fig/tab_ablation.tex
\begin{table}[t]
\centering
\small
\setlength{\tabcolsep}{4pt}
\resizebox{\columnwidth}{!}{%
\begin{tabular}{ll rr}
\toprule
Axis & Variant & vis MSE & vis gain \\
\midrule
Alignment loss & SigLIP + frozen & 0.0872 & $-0.135$ \\
               & Ours (MSE) & \textbf{0.0270} & \textbf{+0.648} \\
\midrule
Logit scale & SigLIP & 0.0863 & $-0.124$ \\
            & SigLIP + fixed & 0.0725 & +0.056 \\
\midrule
Action branch & SigLIP + frozen & 0.0872 & $-0.135$ \\
              & SigLIP + fixed & 0.0725 & +0.056 \\
\midrule
Codebook & SigLIP + fixed & 0.0725 & +0.056 \\
         & SigLIP + fixed + large & 0.0692 & +0.099 \\
\bottomrule
\end{tabular}}
\caption{\textbf{Design ablations} (human set). Each block contrasts two variants along the named design axis; the alignment-loss block holds the action branch frozen. vis gain is relative to the hold-initial-pose baseline.}
\label{tab:ablation}
\end{table}

%% file: fig/tab_params.tex
\begin{table}[t]
\centering
\small
\setlength{\tabcolsep}{5pt}
\begin{tabular}{lll}
\toprule
Symbol & Meaning & Value \\
\midrule
$n_c$        & number of action codes   & 16        \\
$d$          & code dimension           & 128       \\
$V$          & codebook capacity        & 512       \\
$H$          & frame window             & 32        \\
$d_a$        & action dimension         & 14        \\
$\alpha_{\mathrm{rec}}$ & reconstruction weight & 0.5 \\
$\beta$      & commit weight            & 0.1       \\
$\alpha_{\mathrm{align}}$ & alignment weight & 1.0    \\
---          & joint action-branch lr   & $2{\times}10^{-5}$ \\
---          & large codebook ($n_c$/$V$) & 32 / 2048 \\
---          & SigLIP ($\alpha_{\mathrm{rec}}$/$\beta$/$\alpha_{\mathrm{align}}$) & 1 / 1 / 0.1 \\
---          & fixed logit scale $e^{s}$ & 10       \\
\bottomrule
\end{tabular}
\caption{\textbf{Implementation parameters.} Symbols used in the text and their concrete values. The default tokenizer codebook is $n_c{=}16$, $V{=}512$; the large-codebook variant uses $n_c{=}32$, $V{=}2048$. Loss weights for the SigLIP variants are listed separately.}
\label{tab:params}
\end{table}

%% file: sec/5_conclusion.tex
\section{Conclusion}
\label{sec:conclusion}

We presented \hala, a latent action model for transferring manipulation knowledge from human videos to robot policies through \emph{action-grounded} latent alignment.
At the tokenizer level, regressing visual latents directly onto the quantized codes of an executable action vocabulary---matching both direction and magnitude---yields the best visual-to-action reconstruction on both human and robot benchmarks while preserving the frozen action vocabulary.
At the data level, ego2robot turns egocentric episodes into frame-aligned multi-embodiment replays that supply grounded action labels for human episodes.
On the unified benchmark, this grounding improves visual-to-action reconstruction by roughly an order of magnitude over the original CLAP alignment, whose EMA visual surrogate leaves human-video latents far less decodable into executable actions.
Because \hala does not depend on a specific base policy, we expect it to serve as a reusable latent action model for human-video pretraining of VLAs more broadly.
This report validates \hala as a latent action model only; evaluation of a downstream VLA policy trained on the grounded latents is not yet performed and is left to follow-up work.

\paragraph{Future work.}
We plan to \emph{validate \hala in downstream VLA policies} by using the action-grounded latents to pretrain and then post-train vision-language-action policies on robot, ego, and synthetic data at scale, to understand how grounding latent actions in an executable vocabulary improves policy learning and cross-embodiment generalization. To this end, \cref{sec:appendix} describes the three-tower policy architecture---a mixture-of-transformers with a latent-action middle tower---that we propose for this validation, together with the training recipe.

%% file: sec/A_appendix.tex
\appendix
\section{Three-Tower Policy Architecture for Follow-Up Validation}
\label{sec:appendix}

To evaluate \hala's action-grounded latents, we plan to couple the trained \hala with a downstream VLA policy. This appendix records the three-tower policy architecture we intend to use and its training attention design.

\input{fig/architecture}

\subsection{Three towers.}
The policy adopts the implementation of \pizerofive~\cite{black2025pi05} and inserts a third Gemma-300m tower between the VLM prefix and the action expert (\cref{fig:architecture}), forming a three-tower mixture-of-transformers~\cite{mot2024}.
The sequence is
\begin{equation}
[\; \underbrace{\text{SigLIP} + \text{language}}_{\text{prefix, tower }0} \;\|\; \underbrace{\text{DINO} + \text{noisy codes}}_{\text{LAM middle, tower }1} \;\|\; \underbrace{\text{noisy actions}}_{\text{expert, tower }2} \;].
\end{equation}
The prefix is identical to the original \pizerofive prefix.
The LAM middle concatenates frozen DINOv3 tokens of the head camera with noised VQ code tokens of dimension $d$; both run through the LAM tower, with the flow timestep injected via adaRMS conditioning.
The DINOv3 instance is \emph{shared} with the frozen \hala tokenizer that produces the code targets, so conditioning features and targets come from exactly the same encoder.
The expert generates an $H$-step action chunk with a fixed number of steps executed per chunk at deployment.

\subsection{Hierarchical attention.}
Let $b_k \in \{0,1\}$ mark segment starts and $c_k = \sum_{j \le k} b_j$ the cumulative tower index of token $k$.
With padding mask $p$, the attention mask is
\begin{equation}
M_{k,j} = p_j \,\wedge\, \mathbf{1}\!\left[ c_j \le c_k \right].
\label{eq:mask}
\end{equation}
Tokens within the same tower attend bidirectionally; a higher tower attends to all lower towers; a lower tower never attends to a higher one.
Thus the LAM tower attends to the prefix but not the expert, and the expert attends to both the prefix and the middle.
The prefix computation is unaffected by the presence of the middle tower.

\subsection{Latent action flow matching.}
The LAM tower learns to denoise executable latent actions conditioned on the VL prefix and the head-camera DINOv3 features.
The code targets are generated online by the frozen \hala visual-VAE: head-camera frames $[t, t{+}H]$ $\to$ DINOv3 features $\to$ $\za \in \mathbb{R}^{n_c \times d}$.
During training, the LAM tower samples its own flow time $\tau$, independent of the expert's, from a shifted Beta distribution and regresses the velocity of the noised codes:
\begin{equation}
\begin{aligned}
z_\tau &= \tau\,\epsilon_z + (1-\tau)\,\za, \\
\mathcal{L}_{\mathrm{LAM}} &= \mathbb{E}\big\| v_\phi(z_\tau, \tau, \cdot) - (\epsilon_z - \za) \big\|_2^2 ,
\end{aligned}
\label{eq:lamfm}
\end{equation}
The total loss is
\begin{equation}
\mathcal{L} = \mathcal{L}_{\mathrm{expert}} + \lambda\,\mathcal{L}_{\mathrm{LAM}} .
\label{eq:total}
\end{equation}

\subsection{LAM dropout.}
During training, each sample independently drops the expert$\rightarrow$LAM attention with probability $p_{\mathrm{drop}}$.
Naively zeroing the mask block is not sufficient: cumsum-based RoPE position ids would still count the middle tokens, shifting the positions of the expert relative to stock \pizerofive.
We therefore also remove the middle segment from the position-id cumsum for dropped samples.
Formally, for a dropped sample, the attention rows of the expert over prefix tokens, its keys/values, and its RoPE positions are all identical to those in a forward pass of the original two-tower model; since the prefix never attends to the middle (\cref{eq:mask}), the prefix states are identical as well.
This has two consequences: (i) a fraction $p_{\mathrm{drop}}$ of training steps are exact \pizerofive fine-tuning steps, protecting the pretrained policy; (ii) at inference, the middle tower can be disabled, in which case the policy decodes \emph{exactly} as \pizerofive, enabling clean attribution of any gains to the LAM tower.

\subsection{Training plan.}
In this validation, we will (i) pretrain the three-tower policy with a large data budget on the \cref{tab:data} mixture, grounding the latent-action middle tower in the executable vocabulary rather than an EMA surrogate; and (ii) post-train our policy on task-specific robot demonstrations.

%% file: fig/architecture.tex
\begin{figure*}[t]
\centering
\includegraphics[width=\textwidth]{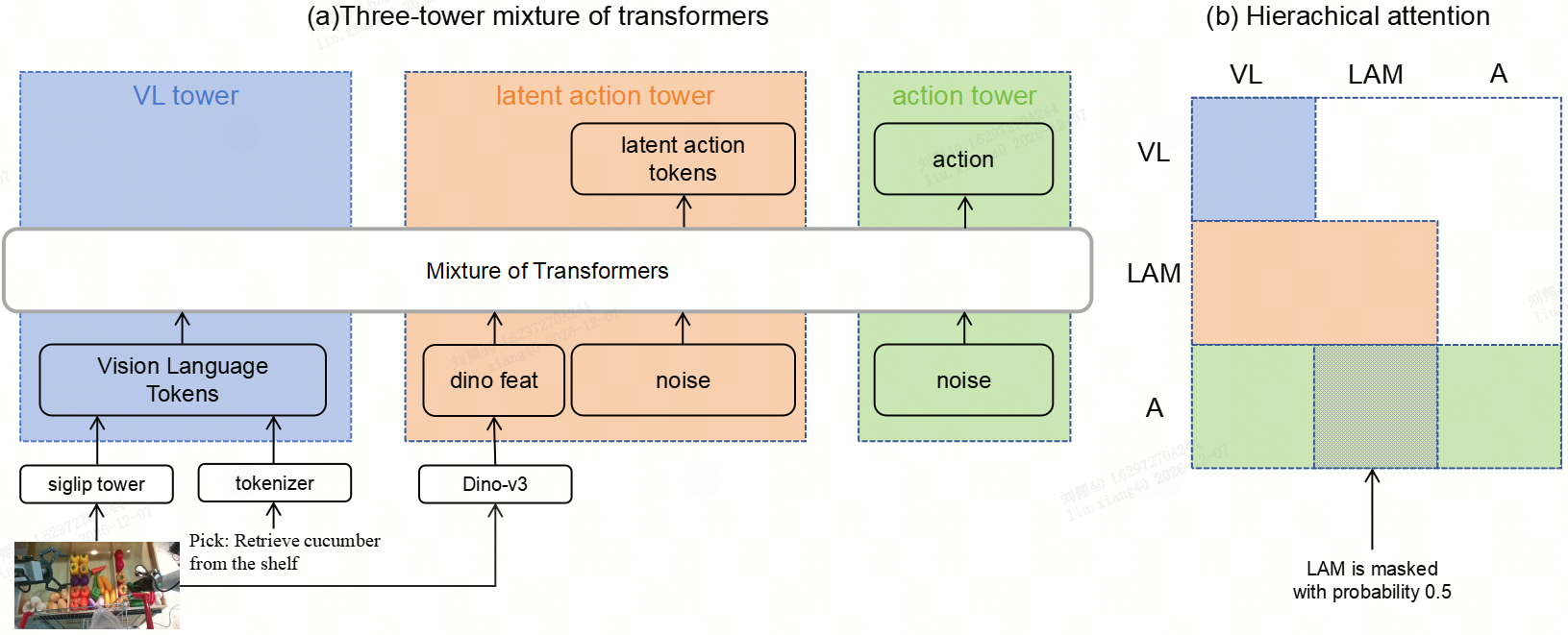}
\caption{\textbf{Three-tower model.} (a) The \pizerofive prefix (VL tower) is unchanged. A middle LAM tower denoises latent action codes by flow matching, conditioned on frozen DINOv3 features of the head camera; code targets are generated online by the frozen \hala tokenizer from frames $[t, t{+}H]$, sharing the same DINO features. The action expert attends to the prefix and the middle, and flow-matches continuous action chunks. (b) The expert$\rightarrow$LAM attention is dropped per sample with probability $p_{\mathrm{drop}}$. For dropped samples, the model is exactly equivalent to \pizerofive.}
\label{fig:architecture}
\end{figure*}

%% file: main.bbl
\begin{thebibliography}{41}
\providecommand{\natexlab}[1]{#1}
\providecommand{\url}[1]{\texttt{#1}}
\expandafter\ifx\csname urlstyle\endcsname\relax
  \providecommand{\doi}[1]{doi: #1}\else
  \providecommand{\doi}{doi: \begingroup \urlstyle{rm}\Url}\fi

\bibitem[{AgiBot-World Contributors}(2025)]{agibot2025}
{AgiBot-World Contributors}.
\newblock {AgiBot World Colosseo}: A large-scale manipulation platform for
  scalable and intelligent embodied systems.
\newblock \emph{arXiv preprint arXiv:2503.06669}, 2025.

\bibitem[Bjorck et~al.(2025)Bjorck, Casta{\~n}eda, Cherniadev, Da, Ding, Fan,
  Fang, Fox, Hu, Huang, et~al.]{nvidia2025gr00t}
Johan Bjorck, Fernando Casta{\~n}eda, Nikita Cherniadev, Xingye Da, Runyu Ding,
  Linxi Fan, Yu Fang, Dieter Fox, Fengyuan Hu, Spencer Huang, et~al.
\newblock {GR00T N1}: An open foundation model for generalist humanoid robots.
\newblock \emph{arXiv preprint arXiv:2503.14734}, 2025.

\bibitem[Black et~al.(2024)Black, Brown, Driess, Esmail, Equi, Finn, Fusai,
  Groom, Hausman, Ichter, et~al.]{black2024pi0}
Kevin Black, Noah Brown, Danny Driess, Adnan Esmail, Michael Equi, Chelsea
  Finn, Niccolo Fusai, Lachy Groom, Karol Hausman, Brian Ichter, et~al.
\newblock $\pi_0$: A vision-language-action flow model for general robot
  control.
\newblock \emph{arXiv preprint arXiv:2410.24164}, 2024.

\bibitem[Black et~al.(2025)Black, Brown, Darpinian, Dhabalia, Driess, Esmail,
  Equi, Finn, Fusai, et~al.]{black2025pi05}
Kevin Black, Noah Brown, James Darpinian, Karan Dhabalia, Danny Driess, Adnan
  Esmail, Michael Equi, Chelsea Finn, Niccolo Fusai, et~al.
\newblock $\pi_{0.5}$: A vision-language-action model with open-world
  generalization.
\newblock \emph{arXiv preprint arXiv:2504.16054}, 2025.

\bibitem[Brohan et~al.(2023{\natexlab{a}})Brohan, Brown, Carbajal, Chebotar,
  Chen, Choromanski, et~al.]{brohan2023rt2}
Anthony Brohan, Noah Brown, Justice Carbajal, Yevgen Chebotar, Xi Chen,
  Krzysztof Choromanski, et~al.
\newblock {RT-2}: Vision-language-action models transfer web knowledge to
  robotic control.
\newblock \emph{arXiv preprint arXiv:2307.15818}, 2023{\natexlab{a}}.

\bibitem[Brohan et~al.(2023{\natexlab{b}})Brohan, Brown, Carbajal, Chebotar,
  Dabis, Finn, et~al.]{brohan2023rt1}
Anthony Brohan, Noah Brown, Justice Carbajal, Yevgen Chebotar, Joseph Dabis,
  Chelsea Finn, et~al.
\newblock {RT-1}: Robotics transformer for real-world control at scale.
\newblock In \emph{Robotics: Science and Systems (RSS)}, 2023{\natexlab{b}}.
\newblock arXiv:2212.06817.

\bibitem[Bruce et~al.(2024)Bruce, Dennis, Edwards, Parker-Holder, Shi, Hughes,
  Lai, Mavalankar, Steigerwald, Apps, et~al.]{genie2024}
Jake Bruce, Michael Dennis, Ashley Edwards, Jack Parker-Holder, Yuge Shi,
  Edward Hughes, Matthew Lai, Aditi Mavalankar, Richie Steigerwald, Chris Apps,
  et~al.
\newblock Genie: Generative interactive environments.
\newblock In \emph{International Conference on Machine Learning (ICML)}, 2024.

\bibitem[Bu et~al.(2025)Bu, Yang, Cai, Gao, Ren, Yao, Luo, and Li]{univla2025}
Qingwen Bu, Yanting Yang, Jisong Cai, Shenyuan Gao, Guanghui Ren, Maoqing Yao,
  Ping Luo, and Hongyang Li.
\newblock {UniVLA}: Learning to act anywhere with task-centric latent actions.
\newblock In \emph{Robotics: Science and Systems (RSS)}, 2025.

\bibitem[Bu et~al.(2026)Bu, Hu, Zhou, Zhang, Tang, Liu,
  et~al.]{bu2026whatmatters}
Xizhou Bu, Qingda Hu, Lei Zhou, Lingfeng Zhang, Yingbo Tang, Zihao Liu, et~al.
\newblock What matters for latent actions in robot learning.
\newblock \emph{arXiv preprint arXiv:2608.19613}, 2026.

\bibitem[{ByteDance Seed}(2025)]{depthanything3}
{ByteDance Seed}.
\newblock Depth anything 3.
\newblock \url{https://github.com/ByteDance-Seed/depth-anything-3}, 2025.

\bibitem[Carion et~al.(2025)Carion, Gustafson, Hu, Debnath, Hu, Suris, Ryali,
  Alwala, Khedr, Huang, et~al.]{sam3}
Nicolas Carion, Laura Gustafson, Yuan-Ting Hu, Shoubhik Debnath, Ronghang Hu,
  Didac Suris, Chaitanya Ryali, Kalyan~Vasudev Alwala, Haitham Khedr, Andrew
  Huang, et~al.
\newblock {SAM 3}: Segment anything with concepts.
\newblock \emph{arXiv preprint arXiv:2511.16719}, 2025.

\bibitem[Cheang et~al.(2024)Cheang, Chen, Jing, Kong, Li, Li, Liu, Wu, Xu,
  Yang, et~al.]{gr22024}
C.-L. Cheang, G. Chen, Y. Jing, T. Kong, H. Li, Y. Li, Y. Liu, H. Wu, J. Xu, Y.
  Yang, et~al.
\newblock {GR-2}: A generative video-language-action model with web-scale
  knowledge for robot manipulation.
\newblock \emph{arXiv preprint arXiv:2410.06158}, 2024.

\bibitem[Chen et~al.(2025)Chen, Wei, Zhang, Zhang, Wang, Guo, Yang, Wang, Xiao,
  Zhao, Chen, and Bian]{chen2025villax}
Xiaoyu Chen, Hangxing Wei, Pushi Zhang, Chuheng Zhang, Kaixin Wang, Yanjiang
  Guo, Rushuai Yang, Yucen Wang, Xinquan Xiao, Li Zhao, Jianyu Chen, and Jiang
  Bian.
\newblock {Villa-X}: Enhancing latent action modeling in vision-language-action
  models.
\newblock \emph{arXiv preprint arXiv:2507.23682}, 2025.

\bibitem[Chi et~al.(2023)Chi, Feng, Du, Xu, Cousineau, Burchfiel, and
  Song]{diffusionpolicy2023}
Cheng Chi, Siyuan Feng, Yilun Du, Zhenjia Xu, Eric Cousineau, Benjamin
  Burchfiel, and Shuran Song.
\newblock Diffusion policy: Visuomotor policy learning via action diffusion.
\newblock In \emph{Robotics: Science and Systems (RSS)}, 2023.

\bibitem[Dai et~al.(2026)Dai, Lan, Zhou, Zhao, Su, Tong, Guan, and
  Yang]{dai2026conla}
Weisheng Dai, Kai Lan, Jianyi Zhou, Bo Zhao, Xiu Su, Junwen Tong, Weili Guan,
  and Shuo Yang.
\newblock {ConLA}: Contrastive latent action learning from human videos for
  robotic manipulation.
\newblock \emph{arXiv preprint arXiv:2602.00557}, 2026.

\bibitem[Grauman et~al.(2022)Grauman, Westbury, Byrne, Chavis, Furnari,
  Girdhar, Hamburger, Jiang, Liu, Liu, et~al.]{ego4d2022}
Kristen Grauman, Andrew Westbury, Eugene Byrne, Zachary Chavis, Antonino
  Furnari, Rohit Girdhar, Jackson Hamburger, Hao Jiang, Miao Liu, Xingyu Liu,
  et~al.
\newblock Ego4d: Around the world in 3,000 hours of egocentric video.
\newblock In \emph{IEEE/CVF Conference on Computer Vision and Pattern
  Recognition (CVPR)}, pages 18995--19012, 2022.

\bibitem[Grauman et~al.(2024)Grauman, Westbury, Torresani, Kitani, Malik,
  Afouras, et~al.]{egoexo4d2024}
Kristen Grauman, Andrew Westbury, Lorenzo Torresani, Kris Kitani, Jitendra
  Malik, Triantafyllos Afouras, et~al.
\newblock Ego-exo4d: Understanding skilled human activity from first- and
  third-person perspectives.
\newblock In \emph{IEEE/CVF Conference on Computer Vision and Pattern
  Recognition (CVPR)}, 2024.
\newblock arXiv:2311.18259.

\bibitem[Hoque et~al.(2025)Hoque, Huang, Yoon, Sivapurapu, and
  Zhang]{egodex2025}
Ryan Hoque, P. Huang, D.~J. Yoon, M. Sivapurapu, and J. Zhang.
\newblock Egodex: Learning dexterous manipulation from large-scale egocentric
  video.
\newblock \emph{arXiv preprint arXiv:2505.11709}, 2025.

\bibitem[Khazatsky et~al.(2024)Khazatsky, Pertsch, Nair, Balakrishna, Dasari,
  Karamcheti, Nasiriany, Srirama, Chen, Ellis, et~al.]{droid2024}
Alexander Khazatsky, Karl Pertsch, Suraj Nair, Ashwin Balakrishna, Sudeep
  Dasari, Siddharth Karamcheti, Soroush Nasiriany, Mohan~Kumar Srirama,
  Lawrence~Yunliang Chen, Kirsty Ellis, et~al.
\newblock {DROID}: A large-scale in-the-wild robot manipulation dataset.
\newblock \emph{arXiv preprint arXiv:2403.12945}, 2024.

\bibitem[Kim et~al.(2024)Kim, Pertsch, Karamcheti, Xiao, Balakrishna, Nair,
  Rafailov, Foster, Lam, Sanketi, et~al.]{kim2024openvla}
Moo~Jin Kim, Karl Pertsch, Siddharth Karamcheti, Ted Xiao, Ashwin Balakrishna,
  Suraj Nair, Rafael Rafailov, Ethan Foster, Grace Lam, Pannag Sanketi, et~al.
\newblock {OpenVLA}: An open-source vision-language-action model.
\newblock In \emph{Conference on Robot Learning (CoRL)}, 2024.
\newblock arXiv:2406.09246.

\bibitem[Liu et~al.(2025)Liu, Wu, Li, Tan, Chen, Wang, Xu, Su, and
  Zhu]{rdt2025}
Songming Liu, Lingxuan Wu, Bangguo Li, Hengkai Tan, Huayu Chen, Zhengyi Wang,
  Ke Xu, Hang Su, and Jun Zhu.
\newblock {RDT-1B}: A diffusion foundation model for bimanual manipulation.
\newblock In \emph{International Conference on Learning Representations
  (ICLR)}, 2025.

\bibitem[{Octo Model Team} et~al.(2024){Octo Model Team}, Ghosh, Walke,
  Pertsch, Black, Mees, Dasari, Hejna, et~al.]{octo2024}
{Octo Model Team}, Dibya Ghosh, Homer Walke, Karl Pertsch, Kevin Black, Oier
  Mees, Sudeep Dasari, Joey Hejna, et~al.
\newblock Octo: An open-source generalist robot policy.
\newblock In \emph{Robotics: Science and Systems (RSS)}, 2024.

\bibitem[O'Neill et~al.(2024)O'Neill, Rehman, Maddukuri, Gupta, Padalkar, Lee,
  Pooley, Gupta, Mandlekar, Jain, et~al.]{oxe2023}
Abby O'Neill, Abdul Rehman, Abhiram Maddukuri, Abhishek Gupta, Abhishek
  Padalkar, Abraham Lee, Acorn Pooley, Agrim Gupta, Ajay Mandlekar, Ajinkya
  Jain, et~al.
\newblock Open {X-Embodiment}: Robotic learning datasets and {RT-X} models.
\newblock In \emph{IEEE International Conference on Robotics and Automation
  (ICRA)}, 2024.

\bibitem[Punamiya et~al.(2026)Punamiya, Kareer, Liu, Citron, Qiu, Cai,
  Gavryushin, Chen, Liconti, Zhu, et~al.]{egoverse2025}
Ryan Punamiya, Simar Kareer, Zeyi Liu, Josh Citron, Ri-Zhao Qiu, Xiongyi Cai,
  A. Gavryushin, J. Chen, D. Liconti, L.~Y. Zhu, et~al.
\newblock Egoverse: An egocentric human dataset for robot learning from around
  the world.
\newblock \emph{arXiv preprint arXiv:2604.07607}, 2026.

\bibitem[{Qwen Team}(2026)]{qwenrobotmanip}
{Qwen Team}.
\newblock Qwen-robotmanip technical report: Alignment unlocks scale for robotic
  manipulation foundation models.
\newblock Technical report, Alibaba Group, 2026.
\newblock \url{https://github.com/QwenLM/Qwen-RobotManip}.

\bibitem[Sim{\'e}oni et~al.(2025)Sim{\'e}oni, Vo, Seitzer, Baldassarre, Oquab,
  Jose, Khalidov, Szafraniec, Yi, Ramamonjisoa, et~al.]{dinov3}
Oriane Sim{\'e}oni, Huy~V. Vo, Maximilian Seitzer, Federico Baldassarre, Maxime
  Oquab, Cijo Jose, Vasil Khalidov, Marc Szafraniec, Seung Yi, Micha{\"e}l
  Ramamonjisoa, et~al.
\newblock {DINOv3}.
\newblock \emph{arXiv preprint arXiv:2508.10104}, 2025.

\bibitem[{The LoongForge Authors}(2026)]{LoongForge2026}
{The LoongForge Authors}.
\newblock Loongforge: A high-performance framework for training llms, vlms,
  diffusion, and embodied models.
\newblock \url{https://github.com/baidu-baige/LoongForge}, 2026.

\bibitem[Todorov et~al.(2012)Todorov, Erez, and Tassa]{mujoco2012}
Emanuel Todorov, Tom Erez, and Yuval Tassa.
\newblock Mujoco: A physics engine for model-based control.
\newblock In \emph{IEEE/RSJ International Conference on Intelligent Robots and
  Systems (IROS)}, pages 5026--5033, 2012.

\bibitem[van~den Oord et~al.(2017)van~den Oord, Vinyals, and
  Kavukcuoglu]{vqvae2017}
Aaron van~den Oord, Oriol Vinyals, and Koray Kavukcuoglu.
\newblock Neural discrete representation learning.
\newblock In \emph{Advances in Neural Information Processing Systems
  (NeurIPS)}, 2017.

\bibitem[Wang et~al.(2026)Wang, Lin, Chen, Yuan, Liang, Huang,
  et~al.]{wang2026ego2robot}
Ye Wang, Pei Lin, Xiong-Hui Chen, Haoqi Yuan, Zhixuan Liang, Yiyang Huang,
  et~al.
\newblock Ego2robot: Scalable robot data synthesis from egocentric human data.
\newblock \emph{arXiv preprint arXiv:2608.02580}, 2026.

\bibitem[Wei et~al.(2026)Wei, Zhou, Mao, Xu, Liang, Zhang, et~al.]{cdlam2026}
Yufan Wei, Kun Zhou, Lingjun Mao, Ziming Xu, Shuang Liang, Zijun Zhang, et~al.
\newblock Causally debiased latent action model for embodied action-conditioned
  world models.
\newblock \emph{arXiv preprint arXiv:2607.09185}, 2026.

\bibitem[Xie et~al.(2026)Xie, Cao, Weng, Xing, Chen, Shen, Leng, Wu, and
  Jiang]{xie2026human2robot}
Sicheng Xie, Haidong Cao, Zejia Weng, Zhen Xing, Haoran Chen, Shiwei Shen,
  Jiaqi Leng, Zuxuan Wu, and Yu-Gang Jiang.
\newblock Human2robot: Learning robot actions from paired human-robot videos.
\newblock In \emph{AAAI Conference on Artificial Intelligence}, 2026.
\newblock arXiv:2502.16587.

\bibitem[Yang et~al.(2026)Yang, Li, Zhang, Guo, Huang, Hu, Dai, and
  Xia]{gdlam2026}
Jiarui Yang, Jiawei Li, Jiale Zhang, Hang Guo, Wen Huang, Maowei Hu, Tao Dai,
  and Shu-Tao Xia.
\newblock {GDLAM}: Group-disentangled latent action model for highly
  disentangled embodied pretraining.
\newblock \emph{arXiv preprint arXiv:2609.26118}, 2026.

\bibitem[Ye et~al.(2024)Ye, Jang, Jeon, Joo, Yang, Peng, Mandlekar, Tan, Chao,
  Lin, et~al.]{ye2025lapa}
Seonghyeon Ye, Joel Jang, Byeongguk Jeon, Sejune Joo, Jianwei Yang, Baolin
  Peng, Ajay Mandlekar, Reuben Tan, Yu-Wei Chao, Bill~Yuchen Lin, et~al.
\newblock Latent action pretraining from videos.
\newblock \emph{arXiv preprint arXiv:2410.11758}, 2024.

\bibitem[Ye et~al.(2026)Ye, Fu, Lv, Hou, Cen, Kong, et~al.]{ye2026datapyramid}
Yifan Ye, Yankai Fu, Yaoxu Lv, Bohan Hou, Jun Cen, Lingdong Kong, et~al.
\newblock Data pyramid for embodied manipulation.
\newblock \emph{arXiv preprint arXiv:2607.24744}, 2026.

\bibitem[Zakka(2026)]{mink}
Kevin Zakka.
\newblock Mink: Python inverse kinematics based on {MuJoCo}.
\newblock \url{https://github.com/kevinzakka/mink}, 2026.

\bibitem[Zhai et~al.(2023)Zhai, Mustafa, Kolesnikov, and Beyer]{siglip2023}
Xiaohua Zhai, Basil Mustafa, Alexander Kolesnikov, and Lucas Beyer.
\newblock Sigmoid loss for language image pre-training.
\newblock In \emph{IEEE/CVF International Conference on Computer Vision
  (ICCV)}, 2023.

\bibitem[Zhang et~al.(2025)Zhang, Pearce, Zhang, Wang, Chen, Shen, Zhao, and
  Bian]{zhang2025lamlearn}
Chuheng Zhang, Tim Pearce, Pushi Zhang, Kaixin Wang, Xiaoyu Chen, Wei Shen, Li
  Zhao, and Jiang Bian.
\newblock What do latent action models actually learn?
\newblock In \emph{Advances in Neural Information Processing Systems
  (NeurIPS)}, 2025.
\newblock arXiv:2506.15691.

\bibitem[Zhang et~al.(2026)Zhang, Wang, Gao, Su, Dai, Zhou, Lu, and
  Tang]{zhang2026clap}
Chubin Zhang, Jianan Wang, Zifeng Gao, Yue Su, Tianru Dai, Cai Zhou, Jiwen Lu,
  and Yansong Tang.
\newblock {CLAP}: Contrastive latent action pretraining for learning
  vision-language-action models from human videos.
\newblock \emph{arXiv preprint arXiv:2601.04061}, 2026.

\bibitem[Zheng et~al.(2026)Zheng, Niu, Xie, Wang, Xu, Jiang,
  et~al.]{zheng2026egoscale}
Ruijie Zheng, Dantong Niu, Yuqi Xie, Jing Wang, Mengda Xu, Yunfan Jiang, et~al.
\newblock Egoscale: Scaling dexterous manipulation with diverse egocentric
  human data.
\newblock \emph{arXiv preprint arXiv:2602.16710}, 2026.

\bibitem[Zhou et~al.(2023)Zhou, Li, Chan, and Loy]{propainter2023}
Shangchen Zhou, Chongyi Li, Kelvin C.~K. Chan, and Chen~Change Loy.
\newblock Propainter: Improving propagation and transformer for video
  inpainting.
\newblock In \emph{IEEE/CVF International Conference on Computer Vision
  (ICCV)}, pages 10477--10486, 2023.

\end{thebibliography}
